\pdfoutput=1
\documentclass[journal]{IEEEtran}

\usepackage{amsmath,amssymb,amsfonts}
\usepackage{graphicx}
\usepackage{booktabs}
\usepackage{multirow}
\usepackage{array}
\usepackage[table]{xcolor}
\usepackage{cite}
\usepackage[hidelinks]{hyperref}
\usepackage{float}

\allowdisplaybreaks[2]

\definecolor{ourrow}{HTML}{FDF2F2}
\definecolor{subhead}{HTML}{F8FAFC}
\definecolor{gainred}{HTML}{B91C1C}
\definecolor{hdrgray}{HTML}{F2F2F2}
\definecolor{corehdr}{HTML}{DCD9FF}
\definecolor{corecol}{HTML}{F2F1FF}
\definecolor{oursrow}{HTML}{EAF6ED}

\usepackage[ruled,linesnumbered]{algorithm2e}
\SetKwComment{tcp}{\color{gray!75!black}// }{}
\SetArgSty{textnormal}

\usepackage{caption}
\begin{document}
\bstctlcite{IEEEexample:BSTcontrol}
\makeatletter
\def\subsubsection{\@startsection{subsubsection}{3}{\parindent}{0ex plus 0.1ex minus 0.1ex}{0ex}{\normalfont\normalsize\bfseries\itshape}}
\makeatother
\title{CoastWM: Cross-Modal Outage-Aware\\Spatiotemporal World Model\\for Visible-Thermal Tracking}

\author{Hongrui~Liang and~Yunfeng~Yan%
\thanks{Hongrui Liang is with the College of Control Science and Engineering, Zhejiang University, Hangzhou 310027, China (e-mail: liang208263769@gmail.com). Yunfeng Yan is with the College of Electrical Engineering, Zhejiang University, Hangzhou 310027, China (e-mail: yyff@zju.edu.cn). (\textit{Corresponding author: Yunfeng Yan.})}%
}

\markboth{}{Liang and Yan: CoastWM}

\maketitle

\begin{abstract}
Dual-modality tracking over visible and thermal infrared imagery relies on current-frame appearance matching and therefore loses targets during prolonged simultaneous outages. To bridge such outages, we propose CoastWM, a 17.69M-parameter Cross-Modal Outage-Aware Spatiotemporal World Model pairing a frozen dual-modality observer with a learnable dynamics module. From a short observation history, CoastWM sequentially predicts optical flow, warps observer features via forward splatting to estimate relative 3D point maps, and generates future latent features. Differential template readout decodes these latent features into multi-step motion priors, followed by damped velocity extrapolation beyond the rollout horizon. During online inference, pixel-level self-detection, on-demand rollout, and anti-deadlock gating coordinate tracking, coasting, and relocking without external outage flags. Evaluations on LasHeR, zero-shot VTUAV sequences, and real-world unmanned aerial vehicle clips show that CoastWM outperforms larger Transformer trackers under dual-modality outages while preserving clean-sequence accuracy at low rollout overhead. The project page, code, and pretrained models are available at \url{https://liang208263769-bit.github.io/CoastWM}.
\end{abstract}


\section{Introduction}
\begin{figure}[!t]
    \centering
    \includegraphics[width=\columnwidth]{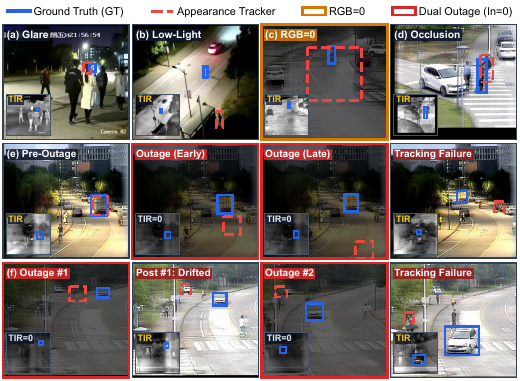}
    \caption{Representative dual-modality tracking failures under (a)~Glare, (b)~Low-Light, (c)~RGB=0, (d)~Occlusion, (e)~continuous Dual Outage, and (f)~periodic Dual Outage (TIR: thermal infrared; $\mathrm{In}=0$: zeroed dual-modality input).}
    \label{fig:teaser}
\end{figure}

\IEEEPARstart{C}{ross}-modal target tracking, defined in this article as dual-modality perception over visible RGB and thermal infrared (TIR) imagery, combines detailed color appearance with illumination-invariant thermal cues for all-weather unmanned aerial vehicle (UAV) surveillance, autonomous navigation, and search and rescue~\cite{gtot,rgbt234,lasher,vtuav}. Under tight onboard compute and memory budgets, deployed trackers face rapid viewpoint shifts and small targets~\cite{fu_uav_survey,lightfcx}. As shown in Fig.~\ref{fig:teaser}, these trackers also encounter severe observation impairments, including glare, low light, single-modality loss, occlusion, and continuous or periodic dual-modality outages. When both modalities vanish over consecutive frames during relative target--camera motion, trackers without dynamic state prediction cannot follow target displacement. Upon observation recovery, the target often lies outside the tracker's search region, causing irreversible tracking failure.

Modern dual-modality trackers excel on clean frames, yet fail once sensory cues vanish. Recent methods adopt pretrained Vision Transformer (ViT) backbones, including ViPT~\cite{vipt}, TBSI~\cite{tbsi}, BAT~\cite{bat}, SDSTrack~\cite{sdstrack}, and SUTrack~\cite{sutrack}, alongside generative fusion in GMMT~\cite{gmmt} and compact design in LightFC-X~\cite{lightfcx}. However, these trackers localize targets by matching current-frame appearance near the previous target box. Consecutive dual-modality outages eliminate valid appearance cues and trigger stalling or spurious drift. Under our Occ-20 blackout protocol over up to 200 frames on 245 LasHeR test sequences, ViPT, BAT, SDSTrack, and SUTrack fall below 0.03 during-outage mean intersection over union (IoU), while LightFC-X reaches only 0.0489. Appearance matching alone therefore cannot bridge prolonged outages.

Existing motion priors and auxiliary predictors also fall short under prolonged outages. Box-level priors, such as constant-velocity (CV) extrapolation and Kalman filtering (KF)~\cite{kalman1960,bytetrack}, propagate boxes linearly without modeling appearance or 3D geometry. These linear priors drift under nonlinear motion and yield no visual features for post-outage verification. Likewise, multi-task predictors using optical flow or 3D geometry only as auxiliary heads impose no explicit feature-transport link into future visual features.

To overcome these appearance and motion limitations, we propose CoastWM, a 17.69M-parameter framework pairing a frozen 9.56M LightFC-X observer with a learnable 8.13M three-stage world model inspired by latent dynamics models~\cite{worldmodels_ha,dreamerv3,jepa}. A prefix-masked gated recurrent unit (GRU) encodes a variable-length history of $K \in \{1,\dots,8\}$ frames into context $C$, and a directed Transformer decoder rolls out $H = 10$ future steps:
\begin{equation}
    C \to F_{1:H} \xrightarrow{\mathrm{splat}} P_{1:H} \to \hat{Z}_{1:H}.
    \label{eq:chain}
\end{equation}
Specifically, this chain predicts adjacent-frame optical flow $F_{1:H}$, warps reference observer features via forward splatting~\cite{softmax_splatting} to estimate relative 3D point maps $P_{1:H}$, and generates future latent features $\hat{Z}_{1:H}$. From $\hat{Z}_{1:H}$, differential template readout decodes prior boxes over the first $H = 10$ rollout steps, after which damped center-velocity extrapolation bounds long-horizon drift. During online inference, pixel-level self-detection and an Anti-Deadlock State-Machine Gate (AD-Gate) trigger sparse rollouts and post-outage recovery without external outage flags. Our main contributions are threefold:
\begin{enumerate}
    \item \textbf{Geometry-Conditioned Latent World Model:} We decouple dual-modality appearance observation from dynamic prediction via a lightweight directed world model that transports features through optical flow and relative 3D point maps from variable-length histories.
    \item \textbf{Flag-Free Sparse Arbitration:} We formulate an online gating pipeline uniting pixel-level outage and glare self-detection, training-set quantile calibration, and three-tier recovery in AD-Gate to sustain low-overhead tracking and recovery.
    \item \textbf{Outage Benchmarking and Mechanistic Analysis:} We evaluate CoastWM across LasHeR outage protocols, zero-shot VTUAV transfer, and real-world UAV clips, supported by causal ablations and internal visualizations that verify outage gains while preserving clean-frame accuracy.
\end{enumerate}

\section{Related Work}
\subsection{Dual-Modality Target Tracking}
Dual-modality tracking spans dual-stream convolutional fusion and one-stream ViT adaptation, supported by benchmarks such as GTOT~\cite{gtot}, RGBT234~\cite{rgbt234}, and LasHeR~\cite{lasher}. Early deep trackers, including CAT~\cite{cat_rgbt}, ADRNet~\cite{adrnet}, APFNet~\cite{apfnet}, MANet++~\cite{manetpp}, and MFGNet~\cite{mfgnet}, adopt dual-stream convolutional branches with attribute-aware or dynamic fusion. Recent methods adapt pretrained one-stream ViT trackers such as OSTrack~\cite{ostrack} through prompt tuning in ProTrack~\cite{protrack} and ViPT~\cite{vipt}, or cross-modal interaction in TBSI~\cite{tbsi} and BAT~\cite{bat}. Further ViT adaptations introduce unified modeling in SUTrack~\cite{sutrack}, state-space temporal modeling in MambaVT~\cite{mambavt}, generative distractor suppression in GMMT~\cite{gmmt}, and corruption-aware distillation in SDSTrack~\cite{sdstrack}. Under occlusion or modality loss, adaptive sample recovery~\cite{liu2024tcsvt_rgbt} and DCTrack~\cite{dctrack} combine reliability detection with online recovery or box-level kinematic extrapolation. Yet neither appearance-centric trackers nor box-level kinematic fallbacks jointly predict pixel motion, relative 3D geometry, and future visual features across prolonged dual-modality outages.

\subsection{Temporal and Lightweight Visual Tracking}
Temporal and lightweight designs improve temporal association and efficiency, yet still assume continuous observations. Temporal Transformer trackers such as STARK~\cite{stark}, ARTrack~\cite{artrack}, ODTrack~\cite{odtrack}, and HIPTrack~\cite{hiptrack} strengthen visible-video association, but their overhead burdens edge and aerial platforms. To lower inference cost, LightTrack~\cite{lighttrack} applies neural architecture search, while SiamAPN++~\cite{siamapn}, TCTrack~\cite{tctrack}, and multi-step UAV trackers~\cite{yuan2024tcsvt_uav} aggregate attentional and temporal context. Likewise, FEAR~\cite{fearch} streamlines feature fusion, and Aba-ViTrack~\cite{hivit_uav} adopts an adaptive ViT. In lightweight dual-modality tracking, CMD~\cite{cmd} distills cross-modal knowledge, and LightFC-X~\cite{lightfcx} extends fully convolutional LightFC~\cite{lightfc} for compact matching. Although VTUAV~\cite{vtuav} highlights aerial small targets and occlusions, existing temporal and lightweight trackers still lack explicit multi-step state prediction under prolonged dual-modality outages.
\subsection{World Models and Geometric Motion Priors}
Bridging prolonged outages goes beyond linear motion priors to combine latent dynamics with 3D scene geometry. Linear image-plane predictors~\cite{kalman1960,bytetrack} handle brief occlusions but drift under nonlinear motion or viewpoint shifts. In contrast, World Models~\cite{worldmodels_ha}, DreamerV3~\cite{dreamerv3}, and I-JEPA~\cite{jepa} roll out compact latent states instead of reconstructing pixels. Meanwhile, optical-flow models such as RAFT~\cite{raft} and SEA-RAFT~\cite{searaft}, forward feature transport via Softmax Splatting~\cite{softmax_splatting}, and 3D point-map prediction via VGGT~\cite{vggt} supply strong motion and geometry priors. However, running dense estimators such as SEA-RAFT and VGGT online is costly and infeasible once current frames vanish. CoastWM therefore uses these two estimators solely as offline teachers to supervise an 8.13M-parameter latent world model for teacher-free online rollouts.

\begin{figure*}[!t]
    \centering
    \includegraphics[width=0.92\textwidth]{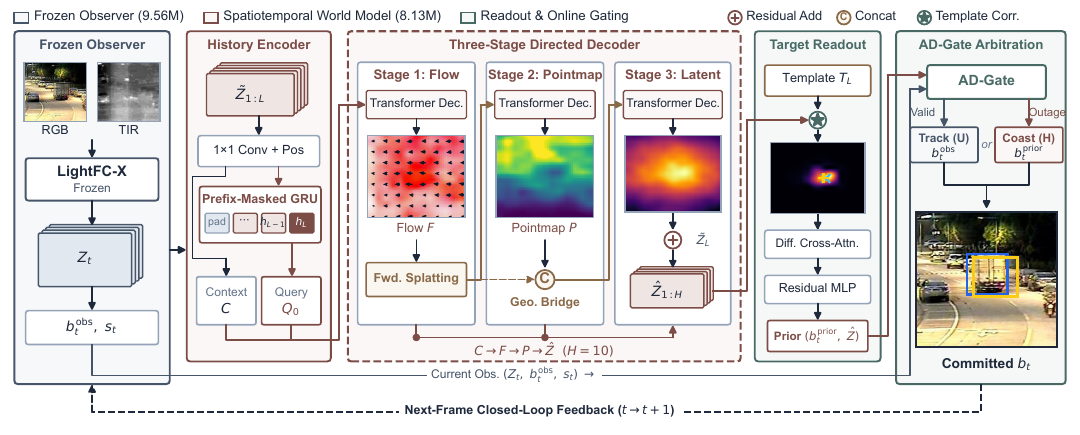}
    \caption{\textbf{Overview of CoastWM.} It pairs a frozen dual-modality observer (RGB and thermal infrared, TIR) with a learnable spatiotemporal world model that sequentially predicts optical flow, relative 3D point maps, and future latent features via forward feature splatting and geometric bridging. Online, differential template readout and AD-Gate arbitrate between observations and rollout priors to commit the target box (yellow: prediction; blue: ground truth, GT) across outages.}
    \label{fig:arch}
\end{figure*}

\section{Methodology}
\subsection{Overall Architecture}
As illustrated in Fig.~\ref{fig:arch}, CoastWM integrates three modules totaling 17.69M parameters to couple dual-modality observation with dynamic state prediction. Tracking begins at $t = 0$ with an initial target box $b_0 = [x_0, y_0, w_0, h_0]$ specifying top-left coordinates and size, and each subsequent frame $t$ supplies an aligned dual-modality RGB and TIR pair $I_t \in \mathbb{R}^{H_{\mathrm{img}} \times W_{\mathrm{img}} \times 6}$. First, a frozen 9.56M TinyViT-based LightFC-X observer $\Phi_{\mathrm{obs}}$~\cite{lightfcx} extracts fused features $Z_t$ and candidate observations. Second, a learnable 8.13M latent world model $\Psi_{\mathrm{wm}}$ encodes an online history buffer and rolls out $H = 10$ future steps of optical flow, relative 3D point maps, and latent features via a three-stage directed decoder. A differential template readout head then decodes these latent features into multi-step rollout priors. Third, AD-Gate arbitrates between current observations and rollout priors to commit the output box $b_t$. In closed-loop operation, tracking and relocking update the history buffer with $(b_t, Z_t)$ and anchor the next search crop at $b_t$. By contrast, coasting freezes this buffer and centers the next search crop on the upcoming rollout prior with an adaptively expanded scale.

At frame $t \ge 1$, CoastWM extracts search-region observations and encodes target boxes into normalized states. Specifically, CoastWM crops a square search region $\Omega(b_t^{\mathrm{anc}}, \alpha_t)$ of side $S_c = \lceil \alpha_t \sqrt{w_t^{\mathrm{anc}} h_t^{\mathrm{anc}}} \rceil$ around anchor $b_t^{\mathrm{anc}} = [x_t^{\mathrm{anc}}, y_t^{\mathrm{anc}}, w_t^{\mathrm{anc}}, h_t^{\mathrm{anc}}]$ with scale $\alpha_t$, resizes the crop to $256 \times 256$, and feeds this input to $\Phi_{\mathrm{obs}}$. The observer $\Phi_{\mathrm{obs}}$ outputs fused features $Z_t \in \mathbb{R}^{416 \times 16 \times 16}$, maximum confidence $s_t \in [0, 1]$, primary box $b_t^{\mathrm{obs}}$, and local-peak candidates $\{b_t^{(m)}\}_{m=1}^M$ with $M \le 5$. Aggregating crop padding yields a patch validity mask $M_t \in \{0, 1\}^{16 \times 16}$ marking padding-free patches as $1$. Each box $b = [x, y, w, h]$ with center $(c_x, c_y) = (x + w/2, y + h/2)$ is mapped to a resolution-normalized log-scale state:
\begin{equation}
u = \left[\frac{c_x}{W_{\mathrm{img}}},\, \frac{c_y}{H_{\mathrm{img}}},\, \ln\frac{w}{W_{\mathrm{img}}},\, \ln\frac{h}{H_{\mathrm{img}}}\right]^{\top} \in \mathbb{R}^4.
\label{eq:state}
\end{equation}
Every box decoded from a predicted state is clipped to image boundaries before subsequent cropping and evaluation.

\subsection{Spatiotemporal World Model}
\subsubsection{History Encoder}
CoastWM maintains an online short-history buffer $\mathcal{B}$ of capacity $L = 8$ to handle variable-length histories $K \in \{1,\dots,8\}$ without padding artifacts. The $K$ buffered entries are right-aligned into slots $\{L-K+1,\dots,L\}$. The remaining $L-K$ left slots are zero-padded in visual features, validity masks, state deltas, and background motion, while their state vectors replicate the earliest valid state. Each slot $s \in \{1,\dots,L\}$ stores a feature-validity flag $v_s \in \{0, 1\}$, set to $0$ for left-padded or feature-free initialization slots and to $1$ for committed observation slots. Online rollouts require $K \ge 2$, $v_L = 1$, and at least one valid patch in slot $L$; otherwise, a cold-start fallback directly commits $b_t^{\mathrm{obs}}$. After recovery from $k_{\mathrm{coast}} \ge 5$ consecutive coasting steps, $\mathcal{B}$ resets to the current frame with $K = 1$ to discard stale pre-outage states.

The history encoder transforms buffer $\mathcal{B}$ into a context memory $C$ and initial future queries $Q_0$. For each slot $s$, the joint mask $\tilde{M}_s = M_s \land v_s$ zeros invalid entries of channel-standardized $Z_s$ to form $\tilde{Z}_s \in \mathbb{R}^{416\times 16\times 16}$, and a $1\times 1$ convolution projects $\tilde{Z}_s$ to $\bar{Z}_s \in \mathbb{R}^{256\times 16\times 16}$ with width $d = 256$. In parallel, each slot assembles a 21-D condition vector $e_s = [u_s, \Delta u_s, g_s^{\mathrm{bg}}, m_s^{\mathrm{mod}}, v_s, \Delta \tau_s] \in \mathbb{R}^{21}$ from the 4-D state, 4-D state delta, 9-D background motion, 2-D modality flags, feature-validity flag, and step indicator. A multilayer perceptron (MLP) then maps standardized $e_s$ into a condition token $c_s \in \mathbb{R}^{256}$. Masked spatial average pooling over $\bar{Z}_s$ with $\tilde{M}_s$ yields $\bar{p}_s \in \mathbb{R}^{256}$, and $x_s = [\bar{p}_s;\, c_s] \in \mathbb{R}^{512}$ drives a prefix-masked GRU from $h_0 = \mathbf{0}$:
\begin{equation}
h_s = v_s\,\mathrm{GRU}(x_s, h_{s-1}) + (1 - v_s)h_{s-1}, \quad s = 1,\dots,L.
\label{eq:pmgru}
\end{equation}
This gated update guarantees prefix-padding invariance of the terminal hidden state $h_L \in \mathbb{R}^{256}$. Next, spatiotemporal positional embeddings $\Pi_s \in \mathbb{R}^{256\times 16\times 16}$ encoding normalized coordinates, relative slot time, and crop scale are added to $\bar{Z}_s$. Flattening all $L\times 256$ position-encoded spatial tokens and appending $\{c_s\}_{s=1}^L$ form the context memory $C \in \mathbb{R}^{2056\times 256}$, where cross-attention masks out spatial tokens with $\tilde{M}_s = 0$ and condition tokens with $v_s = 0$. Finally, summing $\bar{Z}_L$, $\Pi_L$, $h_L$, and a learnable query bias, then adding the $H = 10$ step embeddings across future steps, yields the initial queries $Q_0 \in \mathbb{R}^{(10\times 256)\times 256}$.

\subsubsection{Three-Stage Directed Decoder}
The three-stage directed decoder sequentially predicts adjacent-frame forward optical flow $F_{1:H}$, relative 3D point maps $P_{1:H}$, and future latent features $\hat{Z}_{1:H}$ over $H = 10$ steps. Each stage uses two pre-norm Transformer layers of width $d = 256$, 8 heads, feedforward dimension 1024, Gaussian error linear unit (GELU) activation, and dropout rate 0.1, computing:
\begin{align}
    F_h &= \mathcal{F}_{\theta}\!\big([\mathrm{Dec}_{\mathrm{flow}}(Q_0,\, C)]_h\big), \label{eq:flow} \\
    P_h &= \mathcal{P}_{\psi}\!\big([\mathrm{Dec}_{\mathrm{pt}}(Q_P,\, [C,\, E_F])]_h\big), \label{eq:pt} \\
    \hat{Z}_h &= \tilde{Z}_L + \mathcal{D}_{\phi}\!\big([\mathrm{Dec}_{\mathrm{fut}}(Q_Z,\, [C,\, E_F,\, E_P])]_h\big), \label{eq:futz}
\end{align}
where $h \in \{1,\dots,H\}$, $[\cdot]_h$ extracts the 256 spatial tokens of step $h$, and $\mathrm{Dec}_{\mathrm{flow}}$, $\mathrm{Dec}_{\mathrm{pt}}$, and $\mathrm{Dec}_{\mathrm{fut}}$ denote the three decoder stages with heads $\mathcal{F}_{\theta}$, $\mathcal{P}_{\psi}$, and $\mathcal{D}_{\phi}$. Here, $E_F$ and $E_P$ denote tokenized embeddings of predicted flow and point maps, while $Q_P$ and $Q_Z$ are bridge-updated queries built in Stages~1 and~2. Within each stage, all $H \times 256$ queries attend bidirectionally while masking invalid reference positions with $\tilde{M}_L = 0$ for horizon coherence; across stages, conditioning flows unidirectionally.

\vspace{6pt}
\noindent\textbf{Stage~1: Optical Flow Prediction and Forward Splatting}\par\nopagebreak\vspace{2pt}\noindent
Stage~1 predicts adjacent-frame flow $F_h \in \mathbb{R}^{2\times 64\times 64}$ in $256\times 256$ crop-pixel units from $Q_0$ and context $C$ via the zero-initialized head $\mathcal{F}_{\theta}$ and bilinear upsampling. To bridge Stages~1 and~2, each flow field $F_h$ is bilinearly downsampled to the $16\times 16$ feature grid as $\tilde{F}_h \in \mathbb{R}^{2\times 16\times 16}$. Starting from reference feature $\bar{Z}^{(0)} = \bar{Z}_L$ and validity weight $W^{(0)} = \tilde{M}_L$, stepwise bilinear forward splatting transports $U_h = [\bar{Z}^{(h-1)};\, \tilde{F}_h / 256] \in \mathbb{R}^{258\times 16\times 16}$ for $h = 1,\dots,H$:
\begin{gather}
\big([\bar{Z}^{(h)};\, \tilde{F}_h^{\mathrm{car}}],\, W_h^{\mathrm{raw}}\big) = \mathrm{Splat}\big(U_h,\, \tilde{F}_h,\, W^{(h-1)}\big), \label{eq:splat} \\
W^{(h)} = \min(W_h^{\mathrm{raw}},\, 1). \label{eq:sup}
\end{gather}
Here, $\mathrm{Splat}(\cdot)$ scatters each source cell to its four bilinear neighbors weighted by $W^{(h-1)}$ and normalizes collisions by the accumulated weight lower-bounded at $10^{-6}$, omitting the exponential weighting in~\cite{softmax_splatting}. A $1\times 1$ residual projection then maps $[\bar{Z}^{(h)},\, \tilde{F}_h^{\mathrm{car}},\, W^{(h)}]$ onto $Q_0$ to form Stage~2 queries $Q_P$, where $\tilde{F}_h^{\mathrm{car}}$ is the carried flow and $W^{(h)}$ is the clipped validity weight. In parallel, projecting $\tilde{F}_h / 256$ with step embeddings yields flow memory tokens $E_F$.

\vspace{6pt}
\noindent\textbf{Stage~2: Relative 3D Point-Map Prediction}\par\nopagebreak\vspace{2pt}\noindent
Stage~2 predicts relative 3D point maps $P_h = [X_h, Y_h, Z_h^{\mathrm{dep}}] \in \mathbb{R}^{3\times 64\times 64}$ from $Q_P$ and memory $[C,\, E_F]$ via $\mathcal{P}_{\psi}$. Positive depth $P_h^{(Z)} \equiv Z_h^{\mathrm{dep}}$ is enforced by $\mathrm{softplus}(\cdot) + 10^{-4}$, and $P_h$ is scaled by the training constant $s_p$. To bridge Stages~2 and~3, downsampling $P_h / s_p$ to $16\times 16$ as $\tilde{P}_h$ produces point-map memory tokens $E_P$. A $1\times 1$ residual projection then maps $[\bar{Z}^{(h)},\, \tilde{F}_h^{\mathrm{car}},\, W^{(h)},\, \tilde{P}_h]$ onto $Q_0$ to form Stage~3 queries $Q_Z$.

\vspace{6pt}
\noindent\textbf{Stage~3: Future Latent Feature Rollout}\par\nopagebreak\vspace{2pt}\noindent
Stage~3 predicts residual latent updates from the geometry-updated queries $Q_Z$ and full memory $[C,\, E_F,\, E_P]$ via the zero-initialized head $\mathcal{D}_{\phi}$. Adding these residuals to reference feature $\tilde{Z}_L$ yields the future latent sequence $\hat{Z}_{1:H} \in \mathbb{R}^{H\times 416\times 16\times 16}$.

\subsection{Readout and Online Gating}
\subsubsection{Target Readout}
CoastWM decodes normalized future states $\hat{u}_{1:H}$ via differential template readout to preserve spatial sensitivity for small targets. Let $u_L$ denote the committed reference state with normalized box size $\mathbf{w}_{\mathrm{ref}} = [w_{\mathrm{ref}}, h_{\mathrm{ref}}]^{\top}$. A $3\times 3$ bilinear pooling inside the reference box on $\tilde{Z}_L$, followed by a linear projection, extracts the target template $T_L \in \mathbb{R}^{256}$. Masked, temperature-scaled cross-attention between $T_L$ and position-enhanced features of $\tilde{Z}_L$ and $\hat{Z}_h$ then produces attention maps $A_0, A_h$, expected centers $p_0, p_h$, and attended features $a_0, a_h$. Next, a zero-initialized residual MLP predicts $\delta_h \in \mathbb{R}^4$ from the concatenation of $a_h - a_0$, box-normalized $p_h - p_0$, an MLP-encoded history embedding, and the step-$h$ embedding:
\begin{align}
&\hat{u}_h[:2] = u_L[:2] + (p_h - p_0) + \delta_h[:2] \odot \mathbf{w}_{\mathrm{ref}}, \label{eq:readout_xy} \\
&\hat{u}_h[2:4] = u_L[2:4] + \mathrm{clip}(\delta_h[2:4],\, -3,\, 3). \label{eq:readout_wh}
\end{align}
Because both the Stage~3 head $\mathcal{D}_{\phi}$ and the readout output layer are zero-initialized, $p_h = p_0$ and $\delta_h = \mathbf{0}$ at the start of training, anchoring optimization at a stationary-hold baseline.

Prior box generation combines neural rollout within $H$ steps with damped extrapolation beyond $H$. For coasting step $k \equiv k_{\mathrm{coast}} \le H$, $\hat{u}_k$ directly maps to the prior box. For $k > H$ with $m = k - H \ge 1$, CoastWM holds the terminal log-scale $\hat{u}_H[2:4]$ fixed and extrapolates the center using terminal velocity $v_{\mathrm{term}} = \hat{u}_H[:2] - \hat{u}_{H-1}[:2]$ and damping $\gamma = 0.85$:
\begin{equation}
\hat{u}_{H+m}[:2] = \hat{u}_H[:2] + v_{\mathrm{term}}\frac{\gamma(1 - \gamma^m)}{1 - \gamma}.
\label{eq:damped}
\end{equation}
This geometric series accumulates approximately $4.55\,v_{\mathrm{term}}$ at $m = 10$ and converges to $5.67\,v_{\mathrm{term}}$, bounding drift over extended outages at the cost of lag under constant velocity.

\begin{figure}[!t]
    \centering
    \includegraphics[width=\columnwidth]{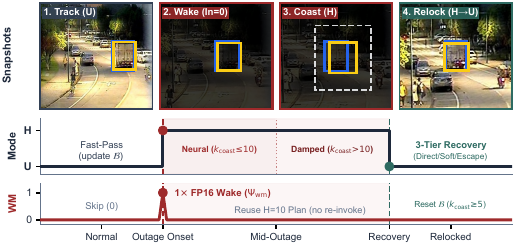}
    \caption{Online arbitration timeline of AD-Gate (blue: GT; yellow: CoastWM; white dashed: expanded search window; WM: world model; $\mathrm{In}=0$: zeroed dual-modality input).}
    \label{fig:adgate}
\end{figure}

\subsubsection{AD-Gate Arbitration}
As shown in Fig.~\ref{fig:adgate} and Algorithm~\ref{alg:coastwm}, AD-Gate arbitrates tracking, coasting, and recovery without external outage flags. It maintains state $\mathrm{mode} \in \{\texttt{U}, \texttt{H}\}$ denoting Track or Coast, coasting count $k_{\mathrm{coast}}$, and confidence moving average $\bar{s}_t$. Online decisions evaluate relative confidence $r_t = s_t / \max(\bar{s}_t, 0.25)$, prior-normalized center jump $d_t$, and area ratio $\rho_t$. AD-Gate also computes latent similarity $c_t^{(m)} = \cos(\psi(\tilde{Z}_t, b_t^{(m)}),\, \psi(\hat{Z}_h, b_t^{\mathrm{prior}}))$ with $h = \min(k_{\mathrm{coast}} + 1,\, H)$, where $\psi(\cdot, b)$ averages spatial features over box $b$.

Three mechanisms govern this arbitration:
\begin{enumerate}
    \item \textbf{Pixel-Level Self-Detection and Glare Adaptation:} A $4\times$-strided scan marks a modality valid if its pixel standard deviation exceeds $1.2$ or maximum exceeds $6.0$; dual failure immediately enters mode~$\texttt{H}$. When visible glare, indicated by saturation $\ge 238$ or high local mean, co-occurs with healthy thermal texture having local standard deviation $\ge 5.0$ or global $\ge 6.5$, AD-Gate relaxes confidence thresholds if $d_t$ and $\rho_t$ remain bounded to curb false coasting.
    \item \textbf{On-Demand Fast-Pass Rollout:} On healthy frames in mode~$\texttt{U}$, Fast-Pass commits $b_t^{\mathrm{obs}}$ and updates $\mathcal{B}$, bypassing $\Psi_{\mathrm{wm}}$ and background motion. Upon anomaly, CoastWM backfills deferred background motion and invokes $\Psi_{\mathrm{wm}}$ once in half-precision (FP16) with single-precision (FP32) fallback for a 10-step plan reused throughout mode~$\texttt{H}$.
    \item \textbf{Three-Tier Recovery and Quantile Calibration:} In mode~$\texttt{H}$, CoastWM commits $b_t^{\mathrm{prior}}$ from the rollout plan and damped extrapolation, freezes $\mathcal{B}$ and $\bar{s}_t$, and expands search scale $\alpha_t$ by $+0.30$ per step up to $6.0$. Recovery tests 1) direct relock, 2) soft-relock for $k_{\mathrm{coast}} \ge 3$ with $c_t^{(m)} \ge 0.55$, and 3) anti-deadlock escape for $k_{\mathrm{coast}} \ge 14$, clearing stale entries in $\mathcal{B}$ when $k_{\mathrm{coast}} \ge 5$. Gate and glare thresholds are calibrated and frozen on a 12-sequence LasHeR training subset.
\end{enumerate}

\begin{algorithm}[!t]
\caption{Online Inference of CoastWM}
\label{alg:coastwm}
\footnotesize
\DontPrintSemicolon
\KwIn{Dual-modality sequence $\{I_t\}_{t=0}^{T}$, initial box $b_0$, \mbox{frozen observer $\Phi_{\mathrm{obs}}$}, world model $\Psi_{\mathrm{wm}}$, \mbox{calibrated AD-Gate.}}
\KwOut{Committed trajectory $\{b_t\}_{t=1}^{T}$.}
Initialize $\Phi_{\mathrm{obs}}$ with $(I_0, b_0)$, buffer $\mathcal{B}$, $\mathrm{mode} \leftarrow \texttt{U}$, $k_{\mathrm{coast}} \leftarrow 0$\;
\For{$t = 1$ \KwTo $T$}{
    \tcp{1. Self-detection \& observation}
    Inspect $I_t$ for dual-modality failure and glare\;
    Anchor search crop at $b_{t-1}$ ($\texttt{U}$) or expanded prior ($\texttt{H}$)\;
    Extract fused features $Z_t$ and candidate boxes via $\Phi_{\mathrm{obs}}$\;
    \BlankLine
    \tcp{2. Fast-Pass bypass (skip $\Psi_{\mathrm{wm}}$)}
    \If{buffer not ready \textbf{or} ($\mathrm{mode}=\texttt{U}$ \textbf{and} Fast-Pass healthy)}{
        Commit observation $b_t^{\mathrm{obs}}$; update $\mathcal{B}$; \textbf{continue}\;
    }
    \BlankLine
    \tcp{3. On-demand rollout ($1\times$ FP16 wake-up)}
    \If{$\mathrm{mode} = \texttt{U}$}{
        {\color{gainred}Compute deferred background motion in $\mathcal{B}$}\;
        {\color{gainred}Roll out 10-step priors from $\mathcal{B}$ via $\Psi_{\mathrm{wm}}$}\;
    }
    \BlankLine
    \tcp{4. AD-Gate arbitration \& buffer update}
    {\color{gainred}Arbitrate tracking, coasting, or recovery via AD-Gate}\;
    \eIf{coast selected}{
        Commit prior $b_t^{\mathrm{prior}}$; $\mathrm{mode} \leftarrow \texttt{H}$; $k_{\mathrm{coast}} \leftarrow k_{\mathrm{coast}} + 1$\;
    }{
        Commit $b_t$; clear $\mathcal{B}$ if $k_{\mathrm{coast}} \ge 5$; push $(b_t, Z_t)$\;
        $\mathrm{mode} \leftarrow \texttt{U}$; $k_{\mathrm{coast}} \leftarrow 0$\;
    }
}
\BlankLine
\renewcommand{\theAlgoLine}{}
{\scriptsize \textit{Note:} Steps in {\color{gainred}red} highlight the core online modules of CoastWM.\par}
\end{algorithm}

\subsection{Offline Supervision and Curriculum Training}
CoastWM trains with offline geometric pseudo-labels so that online inference requires no external teachers. On training windows, SEA-RAFT~\cite{searaft} generates optical flow $F_{1:H}^*$ with forward-backward consistency masks $M^{\mathrm{fl}}$, while VGGT~\cite{vggt} produces median-aligned relative 3D point maps $P_{1:H}^*$ with confidence-filtered validity masks $M^{\mathrm{pt}}$. Combined with future observer features $\tilde{Z}_{1:H}^*$ and ground-truth states $u_{1:H}^*$, all four offline targets remain outside forward rollouts and supervise training via four modular loss groups:
{\medmuskip=2mu
\begin{align}
    &\mathcal{L}_{\mathrm{geom}} = \lambda_{\mathrm{fl}}\mathcal{L}_{\mathrm{SL1}}^{\mathrm{fl}} + \lambda_{\mathrm{pt}}\mathcal{L}_{\mathrm{SL1}}^{\mathrm{pt}}, \label{eq:lgeom} \\[4pt]
    &\mathcal{L}_{\mathrm{fut}}  = \lambda_{\mathrm{ft}}\mathcal{L}_{\mathrm{MSE}}^{\mathrm{tgt}} + \lambda_{\mathrm{fb}}\mathcal{L}_{\mathrm{MSE}}^{\mathrm{bg}}, \label{eq:lfut} \\[4pt]
    &\mathcal{L}_{\mathrm{sp}}   = \lambda_{\mathrm{hm}}\mathcal{L}_{\mathrm{focal}} + \lambda_{\mathrm{sl1}}\mathcal{L}_{L_1}^{\mathrm{crop}} + \lambda_{\mathrm{sgiou}}\mathcal{L}_{\mathrm{GIoU}}^{\mathrm{crop}}, \label{eq:lsp} \\[4pt]
    &\mathcal{L}_{\mathrm{read}} = \lambda_{\mathrm{ul1}}\mathcal{L}_{\mathrm{SL1}}^{u} + \lambda_{\mathrm{ug}}\mathcal{L}_{\mathrm{GIoU}}^{u} + \lambda_{\mathrm{mot}}\mathcal{L}_{\mathrm{mot}} + \lambda_{\mathrm{ce}}\mathcal{L}_{\mathrm{CE}}^{\mathrm{attn}}. \label{eq:lread}
\end{align}}
In \eqref{eq:lgeom}--\eqref{eq:lread}, $\mathcal{L}_{\mathrm{geom}}$ applies scale-normalized masked Smooth-$L_1$ losses with $\beta = 1.0$ over $M^{\mathrm{fl}}$ and $M^{\mathrm{pt}}$ using $\lambda_{\mathrm{fl}} = \lambda_{\mathrm{pt}} = 1.0$. Next, $\mathcal{L}_{\mathrm{fut}}$ computes mean squared error (MSE) normalized separately over valid target and background elements with $\lambda_{\mathrm{ft}} = 4.0$ and $\lambda_{\mathrm{fb}} = 1.0$. Through the frozen LightFC-X localization head, $\mathcal{L}_{\mathrm{sp}}$ combines focal heatmap loss with focusing parameter $\alpha=2$ and negative-decay parameter $\beta=4$, crop-$L_1$, and generalized IoU (GIoU)~\cite{giou} using $\lambda_{\mathrm{hm}} = 0.5$, $\lambda_{\mathrm{sl1}} = 2.0$, and $\lambda_{\mathrm{sgiou}} = 1.0$. Finally, $\mathcal{L}_{\mathrm{read}}$ combines box-normalized state Smooth-$L_1$ with $\beta = 0.25$, full-image GIoU, inter-step motion Smooth-$L_1$ with $\beta = 0.1$, and attention cross-entropy when the future target center lies inside the reference crop with at least one valid spatial token, weighted by $\lambda_{\mathrm{ul1}} = \lambda_{\mathrm{ug}} = 2.0$, $\lambda_{\mathrm{mot}} = 1.5$, and $\lambda_{\mathrm{ce}} = 0.5$.

Table~\ref{tab:curriculum} details the four-stage training curriculum over 4,800 steps. Optimization uses batch size 16, AdamW with weight decay 0.02, \mbox{gradient} clipping at $1.0$, and an 80-step linear warmup followed by cosine decay to $0.1\times$ the initial learning rate (LR) of each stage. Stages~B--D apply mutually exclusive window augmentations: 35\% non-uniform short-history sampling over $K \in \{1,\dots,7\}$ with conditional probabilities 10\%, 22\%, 24\%, 18\%, 10\%, 8\%, and 8\%; 15\% simulated modality degradation; and 50\% unaltered windows. Specifically, simulated degradation perturbs the latest 1--3 valid history slots by randomly zeroing one modality validity flag, adding Gaussian noise of standard deviation $0.25$ and channel dropout $0.15$ to fused features, and zeroing background motion under simulated visible failure. Checkpoint selection maximizes $0.7\,\mathrm{IoU}_{K=8} + 0.3\,\mathrm{IoU}_{K=3}$ on training-split development windows.

\begin{table}[!t]
\centering
\caption{Four-Stage Curriculum Training Schedule.}
\label{tab:curriculum}
\scriptsize
\setlength{\tabcolsep}{0pt}
\begin{tabular*}{\columnwidth}{@{\extracolsep{\fill}}lccccccc@{}}
\toprule
\multirow{2}{*}{\textbf{Stage}} & \multirow{2}{*}{\textbf{Steps}} & \multirow{2}{*}{\textbf{LR}} & \multicolumn{4}{c}{\textbf{Active Losses}} & \multirow{2}{*}{\textbf{Aug.}} \\
\cmidrule(lr){4-7}
 & & & $\mathcal{L}_{\mathrm{geom}}$ & $\mathcal{L}_{\mathrm{fut}}$ & $\mathcal{L}_{\mathrm{sp}}$ & $\mathcal{L}_{\mathrm{read}}$ & \\
\midrule
A (Geom)    & 800   & $2\!\times\!10^{-4}$ & $\checkmark$ & --           & --           & --           & -- \\
B (Future)  & 1,600 & $2\!\times\!10^{-4}$ & $\checkmark$ & $\checkmark$ & $\checkmark$ & --           & $\checkmark$ \\
C (Readout) & 1,000 & $4\!\times\!10^{-4}$ & --           & --           & --           & $\checkmark$ & $\checkmark$ \\
D (Joint)   & 1,400 & $1\!\times\!10^{-4}$ & $\checkmark$ & $\checkmark$ & $\checkmark$ & $\checkmark$ & $\checkmark$ \\
\bottomrule
\end{tabular*}
\par\vspace{4pt}
\begin{minipage}{\columnwidth}
\raggedright\scriptsize
LR: learning rate; Aug.: data augmentation; Geom: geometry. Stage~B scales geometry-branch LR by $0.25\times$; Stage~C freezes world-model feature branches; Stage~D scales world-model feature-branch LR by $0.25\times$ and readout-to-$\hat{Z}$ gradients by $\eta\!=\!0.1$.
\end{minipage}
\end{table}

\section{Experiments}

\begin{table*}[t]
\centering
\caption{Quantitative Comparison on All 245 LasHeR Test Sequences.}
\label{tab:lasher_main}
\footnotesize
\renewcommand{\arraystretch}{1.24}
\setlength{\aboverulesep}{0pt}
\setlength{\belowrulesep}{0pt}
\setlength{\tabcolsep}{11.0pt}
\resizebox{\textwidth}{!}{%
\begin{tabular}{lccc>{\columncolor{corecol}}c>{\columncolor{corecol}}c>{\columncolor{corecol}}c>{\columncolor{corecol}}c>{\columncolor{corecol}}c}
\toprule
\multirow{2}{*}{\textbf{Tracker}} & \multirow{2}{*}{\textbf{Params}} & \multicolumn{2}{c}{\textbf{Clean-Full}} & \multicolumn{3}{c}{\cellcolor{corehdr}\textbf{Occ-20} ($\le$200 Frames)} & \multicolumn{2}{c}{\cellcolor{corehdr}\textbf{NUC-Blank}} \\
\cmidrule(lr){3-4}\cmidrule(lr){5-7}\cmidrule(lr){8-9}
 & & PR $\uparrow$ & SR $\uparrow$ & \cellcolor{corehdr}PR $\uparrow$ & \cellcolor{corehdr}SR $\uparrow$ & \cellcolor{corehdr}$\mathrm{IoU}_{\mathrm{out}}$ $\uparrow$ & \cellcolor{corehdr}PR $\uparrow$ & \cellcolor{corehdr}SR $\uparrow$ \\
\midrule
\rowcolor{hdrgray}\multicolumn{9}{l}{\textbf{Large Vision Transformer Trackers} } \\
ViPT~\cite{vipt}               & 93.36M            & 65.1$^*$ & 52.5$^*$ & 49.54 & 41.89 & 0.0251 & 44.35 & 37.85 \\
BAT~\cite{bat}                 & 92.83M            & \underline{70.2}$^*$ & \underline{56.3}$^*$ & 50.88 & 42.69 & 0.0230 & 47.53 & 40.16 \\
SDSTrack~\cite{sdstrack}       & 107.80M           & 66.5$^*$ & 53.1$^*$ & 48.54 & 40.57 & 0.0236 & 45.49 & 38.33 \\
SUTrack-B224~\cite{sutrack}  & 213.30M$^\dagger$ & \textbf{74.0} & \textbf{60.0} & \underline{63.05} & \underline{52.12} & 0.0234 & \underline{59.50} & \underline{49.42} \\
\midrule
\rowcolor{hdrgray}\multicolumn{9}{l}{\textbf{Lightweight Trackers} } \\
LightFC-X~\cite{lightfcx} (Base)      & 9.56M             & 63.1 & 49.9 & 43.00 & 35.23 & \underline{0.0489} & 45.95 & 37.52 \\
\rowcolor{oursrow}
\textbf{CoastWM (Ours)}               & 17.69M            & 63.0 & 49.8 & \cellcolor{corehdr}\textbf{66.58} & \cellcolor{corehdr}\textbf{53.26} & \cellcolor{corehdr}\textbf{0.3323} & \cellcolor{corehdr}\textbf{69.62} & \cellcolor{corehdr}\textbf{55.32} \\
\bottomrule
\end{tabular}%
}
\par\vspace{3pt}
\begin{minipage}{\textwidth}
\scriptsize PR (precision rate) and SR (success rate) in \%; \textbf{bold}/\underline{underlined}: best/second-best; shaded: dual-modality outages; NUC: non-uniformity correction. $^*$Published scores (Clean-Full uses 1 decimal to match baselines; text deltas use unrounded values). $^\dagger$89.25M vision/text encoder. Occ-20 speed (frames per second, FPS): CoastWM 17.7, LightFC-X 20.9, ViTs 21.1--24.4; CoastWM wake-up across the three protocols: 3.3\%, 3.0\%, 3.6\%.
\end{minipage}
\end{table*}

\subsection{Experimental Setup and Evaluation Protocols}
\label{sec:setup}

\textit{Implementation and Baselines:} All local evaluations run in PyTorch on one NVIDIA A800 GPU with deterministic cuDNN enabled and TensorFloat-32 (TF32) disabled. External baselines use unmodified official weights for ViPT~\cite{vipt}, BAT~\cite{bat}, SDSTrack~\cite{sdstrack}, SUTrack-B224~\cite{sutrack}, and LightFC-X~\cite{lightfcx}. To decouple world-model rollout from online gating, three matched-observer baselines share the same frozen LightFC-X frontend: Freeze-Exp applies confidence-gated static hold with linear crop expansion, while CV-Gate and KF-Gate pair AD-Gate with constant-velocity and Kalman-filter predictors.

\textit{Datasets and Splits:} A single frozen CoastWM checkpoint and frozen AD-Gate thresholds are evaluated across three datasets without fine-tuning. On LasHeR~\cite{lasher}, CoastWM trains on 984 windows from 118 sequences, validates on 50 windows from 10 separate sequences, and calibrates AD-Gate on 12 sequences drawn from these splits. Programmatic checks confirm zero overlap between all training, validation, and calibration splits and the 245 official test sequences. Zero-shot aerial transfer evaluates 30 stratified VTUAV~\cite{vtuav} sequences across eight categories over the first 150 frames, scored strictly on native 10-frame sparse ground truth (GT) without interpolation. Field validation without synthetic blackouts uses eight self-collected DJI UAV $1920\times 1080$ RGB clips at 29.97~frames per second (FPS), totaling 2,491 frames across canopy and overpass occlusions, abrupt gimbal pans, dusk glare, and a building tunnel.

\textit{Evaluation Protocols:} All benchmarks follow flag-free one-pass evaluation (OPE) across five protocols. 1)~Clean-Full covers full LasHeR lengths over 218,774 valid frames, alongside Clean-200 on LasHeR and Clean-150 on VTUAV. 2)~Occ-20 and 3)~RGB-Drop-20 run up to 200 frames on LasHeR across 44,000 valid frames, zeroing both modalities or RGB only over $t \in [40, 59]$ for length $N \ge 65$. Shorter LasHeR sequences shift the blackout to $[t_{\mathrm{s}}, t_{\mathrm{e}}]$ with $t_{\mathrm{s}} = \max(5, \min(40, \lfloor N/3 \rfloor))$ and $t_{\mathrm{e}} = \min(t_{\mathrm{s}} + 19, \max(t_{\mathrm{s}}, N - 3))$, while VTUAV sweeps Occ-$D$ for $D \in \{10, 20, 30, 40\}$ from $t = 40$. 4)~NUC-Blank models periodic non-uniformity correction (NUC) blackouts by zeroing both modalities for 8 frames every 60 frames from $t = 30$ over 200 frames on LasHeR, affecting 244 of 245 sequences, and over 150 frames on VTUAV. 5)~NUC-Hold retains the last healthy thermal frame while zeroing RGB over the same periodic windows.

\textit{Evaluation Metrics:} Evaluation metrics match each benchmark's annotation density. LasHeR reports sequence-averaged precision rate (PR) at $\tau = 20$~pixels (px), success rate (SR), overall mean $\mathrm{IoU}$, during-outage mean $\mathrm{IoU}_{\mathrm{out}}$, and FPS. VTUAV reports maximum PR (MPR) at $\tau = 20$~px, maximum SR (MSR), mean $\mathrm{IoU}$, post-outage recovery rate defined by reaching $\mathrm{IoU} \ge 0.50$ on any post-outage sparse GT frame, and FPS. Unannotated field clips report FPS, coasting-frame ratio, world-model invocation rate, and recovery counts.

\subsection{Quantitative Results on LasHeR and Zero-Shot Transfer to VTUAV}
\label{sec:quant}

Table~\ref{tab:lasher_main} shows that CoastWM improves outage tracking over its frozen LightFC-X observer on all 245 LasHeR sequences while preserving clean-frame accuracy. Under Occ-20, 17.69M CoastWM reaches 66.58\% PR, 53.26\% SR, and 0.3323 $\mathrm{IoU}_{\mathrm{out}}$ at 17.7~FPS with 3.0\% world-model wake-up, amortizing a 10-step rollout per wake-up. Over LightFC-X, CoastWM gains +23.58 percentage points (pp) in PR, +18.04~pp in SR, and +0.2834 in $\mathrm{IoU}_{\mathrm{out}}$. Decomposing this PR gain across valid frames yields $-$0.13~pp pre-outage, +4.11~pp during-outage, and +19.60~pp post-outage, lifting post-outage $\mathrm{IoU}$ from 0.2713 to 0.5142. Paired evaluation against LightFC-X confirms Occ-20 PR gains across all 19 LasHeR attributes from +10.19 to +29.54~pp. Sequence-wise, CoastWM records 195 wins, 14 ties, and 36 losses in PR, with median $\Delta\mathrm{PR} = +12.00$~pp and $p = 1.83 \times 10^{-28}$. Over the 244 valid-outage sequences, CoastWM achieves 219 wins, 10 ties, and 15 losses in $\mathrm{IoU}_{\mathrm{out}}$ with $p = 3.19 \times 10^{-56}$. On Clean-Full, CoastWM preserves LightFC-X accuracy at 63.0\% vs.\ 63.1\% PR and 18.1~FPS, and reaches 73.39\% PR on 200-frame Clean-200. Under RGB-Drop-20, CoastWM lifts PR by +2.87~pp over LightFC-X, from 63.91\% to 66.78\%, at 17.6~FPS and 3.0\% wake-up. Under NUC-Hold, retained thermal texture bypasses single-frame blackout triggers, keeping CoastWM below Freeze-Exp at 69.33\% and SUTrack-B224 at 72.53\%. Even so, CoastWM still outperforms LightFC-X at 67.37\% vs.\ 65.63\% PR and 21.0~FPS. By contrast, under NUC-Blank, CoastWM attains 69.62\% PR and 55.32\% SR at 17.5~FPS and 3.6\% wake-up, surpassing LightFC-X by +23.66~pp PR.

\begin{figure*}[t]
\centering
\includegraphics[width=0.96\textwidth]{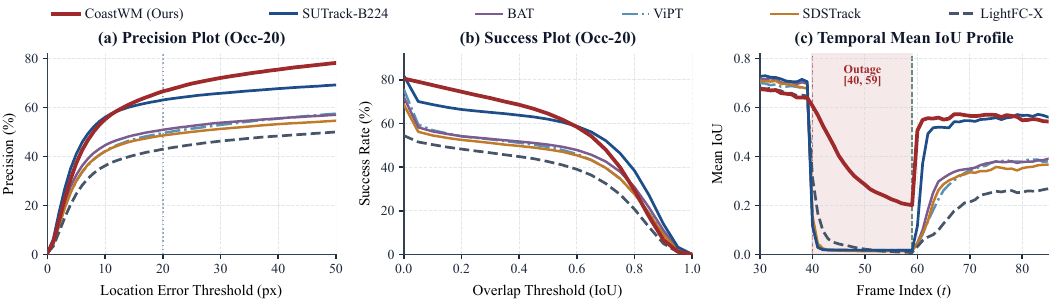}
\caption{Evaluation of all six trackers on the 245 LasHeR test sequences under Occ-20: (a)~OPE precision plot, (b)~OPE success plot, and (c)~temporal mean $\mathrm{IoU}$ across the outage window $t \in [40, 59]$.}
\label{fig:lasher_ope_temporal}
\end{figure*}

Against the four 92.83M--213.30M ViT trackers, CoastWM achieves the highest PR and SR on both Occ-20 and NUC-Blank. On NUC-Blank, CoastWM outperforms ViPT, BAT, and SDSTrack by +22.09 to +25.27~pp PR, and surpasses 213.30M SUTrack-B224 by +10.12~pp at 69.62\% vs.\ 59.50\%. As shown in Fig.~\ref{fig:lasher_ope_temporal}(a)--(b), CoastWM leads Occ-20 precision for $\tau \ge 12$~px and success across $\mathrm{IoU} \in [0, 0.60]$, while SUTrack-B224 edges higher above $\mathrm{IoU} = 0.65$. Overall Occ-20 differences against SUTrack-B224 in PR at $p = 0.0813$ and SR at $p = 0.4210$ are not statistically significant, and SUTrack-B224 remains stronger on Clean-Full, RGB-Drop-20, and speed. However, Fig.~\ref{fig:lasher_ope_temporal}(c) reveals a decisive temporal gap during blackouts. All four ViTs collapse below 0.03 $\mathrm{IoU}$ immediately upon blackout entry, and LightFC-X follows to 0.0489. By contrast, CoastWM coasts smoothly across $t \in [40, 59]$, averaging 0.3336 $\mathrm{IoU}$ vs.\ 0.0231--0.0252 for the four ViTs over the 244 valid-outage sequences, with $p < 1.67 \times 10^{-60}$ against every ViT. Upon recovery at $t = 60$, CoastWM rebounds to 0.56 $\mathrm{IoU}$ within two frames. On single Occ-20 outages, static Freeze-Exp stays competitive at 66.42\% PR and 53.62\% SR, yet the periodic and aerial benchmarks below clearly separate dynamic rollout from static freezing.

\begin{table}[!h]
\centering
\caption{Zero-Shot Aerial Transfer on 30 VTUAV Sequences (MPR, \%).}
\label{tab:vtuav_main}
\scriptsize
\renewcommand{\arraystretch}{1.22}
\setlength{\aboverulesep}{0pt}
\setlength{\belowrulesep}{0pt}
\setlength{\tabcolsep}{3.6pt}
\resizebox{\columnwidth}{!}{%
\begin{tabular}{lcccccc>{\columncolor{corecol}}c}
\toprule
\textbf{Method} & \textbf{Clean} & \textbf{Occ-10} & \textbf{Occ-20} & \textbf{R-Drop} & \textbf{NUC-B} & \textbf{NUC-H} & \cellcolor{corehdr}\textbf{Avg.} \\
\midrule
LightFC-X    & 93.78 & 45.78 & 37.56 & 68.67 & 48.89 & 82.22 & 62.82 \\
CV-Gate      & \underline{94.00} & 91.55 & \underline{90.00} & 70.89 & \underline{90.00} & 82.67 & 86.52 \\
KF-Gate      & 90.44 & 89.11 & 83.33 & \underline{87.11} & 84.67 & 87.56 & 87.04 \\
Freeze-Exp   & 92.67 & \underline{92.89} & \textbf{91.11} & \textbf{89.78} & 89.33 & \underline{89.11} & \underline{90.81} \\
\midrule
\rowcolor{oursrow}
\textbf{CoastWM (Ours)} & \textbf{95.33} & \textbf{93.56} & \textbf{91.11} & 82.89 & \textbf{94.67} & \textbf{90.67} & \cellcolor{corehdr}\textbf{91.37} \\
\bottomrule
\end{tabular}%
}
\par\vspace{3pt}
\begin{minipage}{\columnwidth}
\scriptsize \textbf{Bold}/\underline{underlined}: best/second-best. Clean: Clean-150; R-Drop: RGB-Drop-20; NUC-B: NUC-Blank; NUC-H: NUC-Hold; Avg.: unrounded six-protocol mean.
\end{minipage}
\end{table}

Table~\ref{tab:vtuav_main} shows that CoastWM transfers zero-shot to VTUAV using frozen LasHeR weights and thresholds, winning five of six aerial protocols. CoastWM achieves the highest six-protocol average at 91.37\% MPR and 70.24\% MSR with 1.1\%--2.2\% world-model wake-up, surpassing LightFC-X at 62.82\%, CV-Gate at 86.52\%, KF-Gate at 87.04\%, and Freeze-Exp at 90.81\%. On Clean-150, CoastWM reaches 95.33\% MPR without degradation, whereas KF-Gate at 90.44\% and Freeze-Exp at 92.67\% fall below LightFC-X at 93.78\%. Under Occ-20, CoastWM attains 91.11\% MPR, gaining +53.55~pp over LightFC-X at 37.56\% and surpassing CV-Gate at 90.00\% and KF-Gate at 83.33\%. CoastWM also lifts Occ-20 recovery from 16.7\% to 93.3\% and attains the highest MSR at 69.98\%. On RGB-Drop-20, CoastWM records 82.89\% MPR, trailing Freeze-Exp at 89.78\% yet still exceeding LightFC-X by +14.22~pp. When blackouts extend to 30--40 frames beyond horizon $H=10$, damped-velocity extrapolation scores 84.89\% vs.\ 86.00\% for Freeze-Exp on Occ-30 and 76.89\% vs.\ 80.44\% on Occ-40, reflecting our short-horizon boundary. Under periodic aerial outages, however, CoastWM leads every baseline on NUC-Blank at 94.67\%, surpassing Freeze-Exp by +5.34~pp and CV-Gate by +4.67~pp, and also leads NUC-Hold at 90.67\%.

\subsection{Ablation Studies and Mechanism Analysis}

\begin{table}[!h]
\centering
\caption{Closed-Loop Ablation Study on LasHeR Under Occ-20.}
\label{tab:ablation_cl}
\scriptsize
\renewcommand{\arraystretch}{1.20}
\setlength{\aboverulesep}{0pt}
\setlength{\belowrulesep}{0pt}
\setlength{\tabcolsep}{5.2pt}
\resizebox{\columnwidth}{!}{%
\begin{tabular}{lccc>{\columncolor{corecol}}c>{\columncolor{corecol}}c}
\toprule
\textbf{Variant} & \textbf{SR} $\uparrow$ & \textbf{$\mathrm{IoU}_{\mathrm{out}}$} $\uparrow$ & \textbf{Wake} & \cellcolor{corehdr}\textbf{PR} $\uparrow$ & \cellcolor{corehdr}\textbf{$\Delta$PR} \\
\midrule
LightFC-X (Base)              & 35.23 & 0.0489 & 0.0  & 43.00 & $-$23.58$^*$ \\
\rowcolor{hdrgray}\multicolumn{6}{l}{\textbf{Geometric Path Interventions}} \\
$\mathrm{do}(\mathrm{Point}\!=\!0)$ & 52.31 & 0.3266 & 3.1  & 64.88 & $-$1.70$^*$  \\
$\mathrm{do}(\mathrm{Flow}\!=\!0)$  & 52.16 & 0.3219 & 3.1  & 65.12 & $-$1.46$^\circ$ \\
\rowcolor{hdrgray}\multicolumn{6}{l}{\textbf{Online Gating and Recovery}} \\
Fixed Threshold$^\dagger$     & 52.43 & 0.3271 & 74.8 & 65.13 & $-$1.45$^\circ$ \\
w/o Glare Tolerance           & 52.53 & 0.3298 & 3.2  & 65.65 & $-$0.93$^\circ$ \\
w/o Soft-Relock               & 52.72 & 0.3300 & 2.4  & 65.75 & $-$0.82$^\circ$ \\
w/o Escape                    & 52.73 & 0.3326 & 2.9  & 65.96 & $-$0.62$^\circ$ \\
\rowcolor{hdrgray}\multicolumn{6}{l}{\textbf{History Capacity and Rollout Horizon}} \\
Capacity $L=2$                & 52.57 & 0.3232 & 3.0  & 65.35 & $-$1.23$^\circ$ \\
Capacity $L=4$                & 53.00 & 0.3273 & 3.0  & 66.06 & $-$0.52      \\
Truncated $H_{\mathrm{use}}=5$ & 52.92 & \textbf{0.3351} & 3.1 & 66.08 & $-$0.50 \\
\midrule
\rowcolor{oursrow}
\textbf{CoastWM Full (Ours)}  & \textbf{53.26} & 0.3323 & 3.0 & \cellcolor{corehdr}\textbf{66.58} & \cellcolor{corehdr}\textbf{0.00} \\
\bottomrule
\end{tabular}%
}
\par\vspace{3pt}
\begin{minipage}{\columnwidth}
\scriptsize PR, SR, Wake in \%; $\Delta$PR in pp (unrounded); best in \textbf{bold}; w/o: without. $^\dagger$Fixed threshold w/o AD-Gate/Fast-Pass. Paired $t$-test: $^\circ$raw $p<0.05$; $^*$Holm $p<0.05$.
\end{minipage}
\end{table}

Table~\ref{tab:ablation_cl} confirms that geometric conditioning, sparse gating, and multi-frame history each contribute to closed-loop Occ-20 tracking on all 245 LasHeR sequences, against full CoastWM at $L = 8$, $H = 10$, and 66.58\% PR. Under path-zeroing interventions, blocking Stage~2 3D point maps via $\mathrm{do}(\mathrm{Point}=0)$ causes the largest single-component PR drop of 1.70~pp, remaining significant after Holm correction across all nine ablated variants at $p_{\mathrm{Holm}} = 0.0063$. Zeroing Stage~1 optical flow via $\mathrm{do}(\mathrm{Flow}=0)$ lowers PR by 1.46~pp and reduces $\mathrm{IoU}_{\mathrm{out}}$ to 0.3219. Replacing AD-Gate and Fast-Pass with a fixed threshold cuts PR by 1.45~pp, inflates world-model wake-up from 3.0\% to 74.8\%, and slows inference from 17.7 to 11.2~FPS, verifying the accuracy and efficiency of sparse activation. Removing glare tolerance, soft-relock, or escape individually reduces PR by 0.62--0.93~pp. Expanding history capacity across $L \in \{2, 4, 8\}$ monotonically lifts PR from 65.35\% to 66.58\%. Meanwhile, truncating neural rollout from $H = 10$ to $H_{\mathrm{use}} = 5$ incurs a non-significant 0.50~pp PR drop.

\begin{figure*}[!tp]
    \centering
    \includegraphics[width=0.90\textwidth]{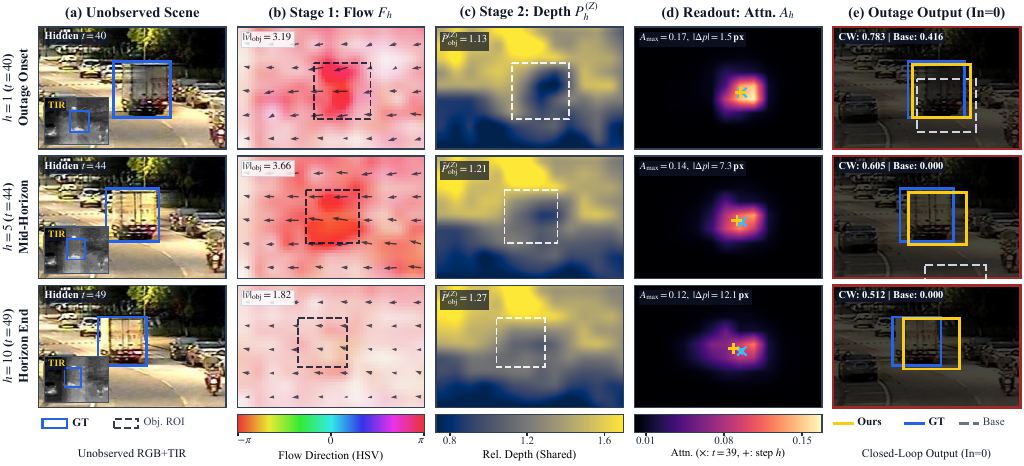}
    \caption{Internal rollout on \texttt{truckgonorth} under Occ-20 ($h \in \{1, 5, 10\}$, $\mathrm{In}=0$): (a)~unobserved RGB+TIR (ROI: region of interest), (b)~flow (HSV: hue--saturation--value), (c)~depth, (d)~attention, and (e)~outputs (CW: CoastWM; Base: LightFC-X).}
    \label{fig:internals}
    \vspace{2pt}
    \includegraphics[width=0.90\textwidth]{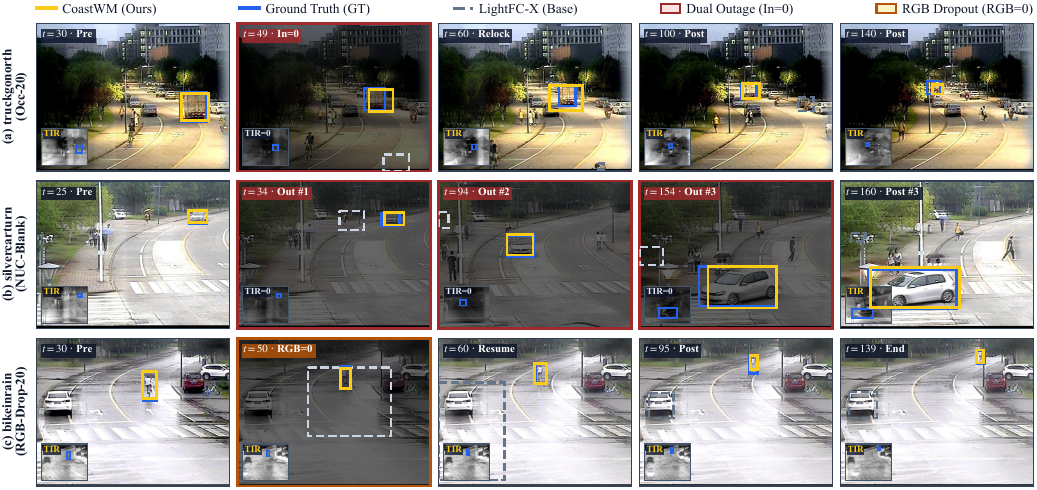}
    \caption{Qualitative closed-loop comparisons on LasHeR under (a)~Occ-20, (b)~NUC-Blank, and (c)~RGB-Drop-20 with thermal insets (TIR: thermal infrared; $\mathrm{In}=0$: zeroed dual-modality input).}
    \label{fig:qual}
\end{figure*}

Figure~\ref{fig:internals} shows coherent internal rollouts on \texttt{truckgonorth} under zero current input at $h \in \{1, 5, 10\}$, namely frames $t \in \{40, 44, 49\}$. In panels~(b)--(c), Stage~1 optical flow $F_h$ tracks the truck's leftward motion while Stage~2 relative depth $P_h^{(Z)}$ preserves foreground--background stratification. In panel~(d), readout attention $A_h$ shifts smoothly by 1.5, 7.3, and 12.1~px from the $t = 39$ reference center $\times$ to $+$. Consequently, CoastWM in panel~(e) retains 0.783, 0.605, and 0.512 IoU across these three steps, whereas LightFC-X collapses from 0.416 to 0.000 IoU by $h = 5$.

\begin{table}[!t]
\centering
\caption{Open-Loop 10-Step Rollout on 50 Development Windows.}
\label{tab:ablation_ol}
\renewcommand{\arraystretch}{1.15}
\setlength{\tabcolsep}{7pt}
\aboverulesep=0pt
\belowrulesep=0pt
\resizebox{\columnwidth}{!}{%
\begin{tabular}{lc>{\columncolor{corecol}}c>{\columncolor{corecol}}c}
\toprule
\rowcolor{hdrgray}
\textbf{Open-Loop Variant} & \textbf{IoU $\uparrow$} & \cellcolor{corehdr}\textbf{Err (px) $\downarrow$} & \cellcolor{corehdr}\textbf{$h=10$ IoU $\uparrow$} \\
\midrule
Stationary Hold & 0.3736 & 31.1 & 0.2040 \\
Constant Velocity & 0.4301 & 42.4 & 0.2695 \\
Implicit Aux Head ($K=3$) & 0.4261 & 27.8 & 0.2662 \\
Implicit Aux Head ($K=8$) & 0.4330 & \underline{27.0} & \underline{0.2773} \\
CoastWM ($K=3$) & 0.4328 & 27.6 & 0.2689 \\
$\mathrm{do}(\mathrm{Flow}=0)$ ($K=8$) & 0.4172 & 28.4 & 0.2552 \\
$\mathrm{do}(\mathrm{Point}=0)$ ($K=8$) & \textbf{0.4434} & 27.4 & 0.2764 \\
\midrule
\rowcolor{oursrow}
\textbf{CoastWM Full ($K=8$)} & \underline{0.4412} & \cellcolor{corehdr}\textbf{26.8} & \cellcolor{corehdr}\textbf{0.2787} \\
\bottomrule
\end{tabular}%
}\\[3pt]
\begin{minipage}{\columnwidth}
\scriptsize Mean 10-step IoU, center error (Err, px), and step-10 IoU ($h=10$) without gating. \textbf{Bold} and \underline{underlined} denote best and second-best.
\end{minipage}
\end{table}

Table~\ref{tab:ablation_ol} diagnoses ungated 10-step open-loop rollout on the 50 development windows, separating the roles of optical flow and 3D point maps. At $K=8$, CoastWM achieves 0.4412 IoU, the best 26.8~px error, and 0.2787 step-10 IoU, outperforming stationary hold, constant velocity, and the implicit auxiliary-head baseline. At $K=3$, CoastWM still retains 0.4328 IoU. Under path zeroing, $\mathrm{do}(\mathrm{Flow}=0)$ cuts open-loop IoU by 0.0240 to 0.4172, with 28.4~px error and 0.2552 step-10 IoU. By contrast, $\mathrm{do}(\mathrm{Point}=0)$ lifts open-loop IoU to 0.4434 yet raises error to 27.4~px and causes the largest 1.70~pp closed-loop PR drop. This divergence indicates that 3D point maps aid relocking by shaping Stage~3 latent features $\hat{Z}_{1:H}$ beyond box readout.

\begin{figure*}[!t]
    \centering
    \includegraphics[width=0.95\textwidth]{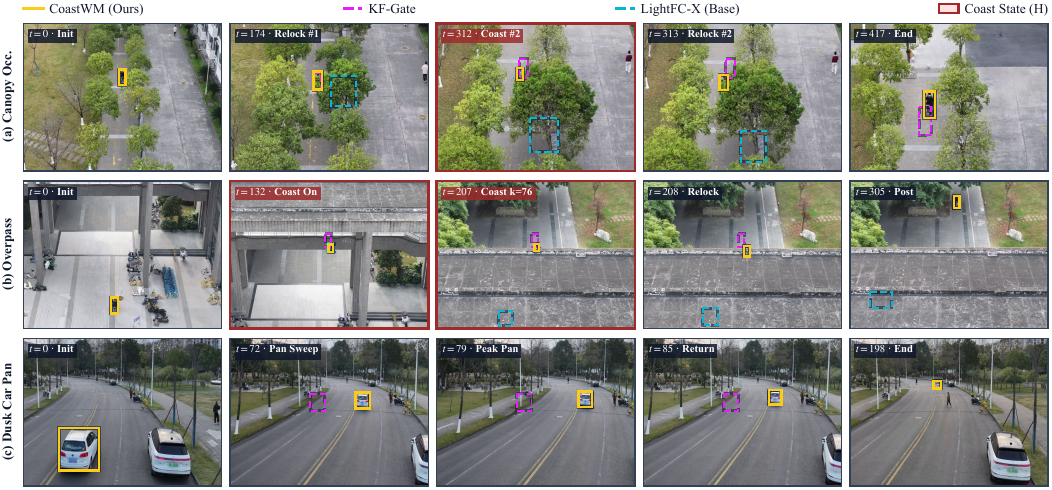}
    \caption{Real-world UAV tracking validation across three representative trackers: (a)~canopy occlusion, (b)~overpass occlusion, and (c)~dusk car pan.}
    \label{fig:uav_field}
\end{figure*}

\subsection{Qualitative Results and Field Validation}
\textit{LasHeR Qualitative Comparisons:} Figure~\ref{fig:qual} illustrates closed-loop recovery across Occ-20, NUC-Blank, and RGB-Drop-20, complementing the dataset-wide paired statistics. In row~(a) on \texttt{truckgonorth} under Occ-20, CoastWM re-centers upon recovery at $t = 60$, cutting center error from 44.9 to 7.5~px. Across the sequence, CoastWM achieves 0.6650 IoU and 88.16\% PR vs.\ 0.2311 IoU and 26.32\% PR for LightFC-X. In row~(b) on \texttt{silvercarturn} under NUC-Blank, CoastWM bridges all three 8-frame curved-trajectory outages to reach 0.8941 IoU and 98.50\% PR, whereas LightFC-X drifts permanently on the first outage at 0.1371 IoU. In row~(c) on \texttt{bikeinrain} under RGB-Drop-20, CoastWM coasts through the 20-frame visible dropout and relocks for 0.6956 IoU and 100.00\% PR, while LightFC-X expands onto a distractor car at 0.2460 IoU.

\textit{Real-World UAV Field Validation:} To assess real-world behavior beyond synthetic blackouts, Table~\ref{tab:uav_field} and Fig.~\ref{fig:uav_field} evaluate all five LightFC-X-based trackers on eight self-collected 1080p UAV RGB clips totaling 2,491 frames. These clips lack framewise GT and thermal channels, and CoastWM reuses frozen LasHeR weights and thresholds. Overall, CoastWM runs at 11.6~FPS with 1.1\% world-model wake-up, attains the lowest coasting ratio among gated controls at 16.4\%, and records 10 clean relocks vs.\ 48 jittery relocks for KF-Gate. Under natural canopy and 76-frame overpass occlusions in Fig.~\ref{fig:uav_field}(a)--(b), CoastWM glides steadily and relocks onto the target upon reappearance, whereas LightFC-X expands onto foliage or stalls on the bridge roof. Under rapid unobstructed gimbal pans in Fig.~\ref{fig:uav_field}(c), CoastWM keeps 0.0\% false coasting, avoiding the 11.6\% false coasting and 382~px pan-sweep lag of KF-Gate. Two extreme clips featuring a 235-frame tunnel and full out-of-view exit exceed short-horizon coasting for all gated trackers. Under full out-of-view exit, however, CoastWM triggers one anti-deadlock escape instead of remaining stuck in Coast mode~$\texttt{H}$ indefinitely.

\begin{table}[!h]
\centering
\caption{Field Validation Telemetry on Eight Real-World UAV Clips.}
\label{tab:uav_field}
\renewcommand{\arraystretch}{1.15}
\setlength{\tabcolsep}{6.0pt}
\aboverulesep=0pt
\belowrulesep=0pt
\resizebox{\columnwidth}{!}{%
\begin{tabular}{lcc>{\columncolor{corecol}}c>{\columncolor{corecol}}c>{\columncolor{corecol}}c}
\toprule
\rowcolor{hdrgray}
\textbf{Method} & \textbf{FPS} & \textbf{Coast} & \cellcolor{corehdr}\textbf{Pan} & \cellcolor{corehdr}\textbf{Relocks} & \cellcolor{corehdr}\textbf{Escapes} \\
\midrule
LightFC-X & 13.2 & 0.0 & 0.0 & 0 & 0 \\
CV-Gate & 12.0 & 18.5 & 0.0 & 15 & 0 \\
KF-Gate & 11.9 & 20.6 & 11.6 & 48 & 1 \\
Freeze-Exp & 13.4 & 20.3 & 0.0 & 5 & 0 \\
\midrule
\rowcolor{oursrow}
\textbf{CoastWM (Ours)} & 11.6 & 16.4 & \cellcolor{corehdr}0.0 & \cellcolor{corehdr}10 & \cellcolor{corehdr}1 \\
\bottomrule
\end{tabular}%
}\\[3pt]
\begin{minipage}{\columnwidth}
\scriptsize Coast (8-clip mean) and Pan (unobstructed gimbal pans) denote coasting ratios in \%. CoastWM world-model wake-up: 1.1\%.
\end{minipage}
\end{table}

\textit{Operational Boundaries:} Three observed boundaries currently constrain practical UAV deployment:
\begin{itemize}
    \item \textit{Beyond-Horizon Lag:} Past the 10-step horizon, damped extrapolation with $\gamma = 0.85$ and bound $5.67\,v_{\mathrm{term}}$ lags under sustained motion or abrupt turns, as seen on VTUAV Occ-30, Occ-40, and the 235-frame tunnel clip.
    \item \textit{Static Thermal Freeze:} Retained thermal textures under NUC-Hold bypass single-frame blackout triggers, yielding 67.37\% PR for CoastWM vs.\ 69.33\% for Freeze-Exp on LasHeR and motivating temporal-difference detection.
    \item \textit{Onboard Deployment:} Measured speeds of 18.1~FPS on LasHeR Clean-Full and 11.6~FPS on 1080p field clips reflect offline GPU PyTorch inference rather than onboard TensorRT deployment with synchronized dual-modality capture.
\end{itemize}

\section{Conclusion}
This work studied flag-free visible-thermal UAV tracking under prolonged dual-modality outages. The directed world model predicts optical flow, relative 3D point maps via forward splatting, and future latent features; AD-Gate coordinates sparse on-demand rollouts and anti-deadlock relocking.

On 245 LasHeR sequences, 17.69M CoastWM surpassed much larger ViT trackers under dual-modality blackouts while preserving clean-sequence accuracy. With the same frozen LightFC-X observer, explicit geometric rollout and sparse gating outperformed fixed-threshold baselines in closed-loop and causal ablations, and surpassed the implicit auxiliary-head baseline in open-loop rollouts. In cross-platform tests on 30 VTUAV sequences and eight real-world UAV clips, the full CoastWM framework generalized without fine-tuning and maintained stable relocking with 1.1\%--2.2\% world-model wake-up.

Future work will build synchronized real-world dual-modality UAV benchmarks, add temporal-difference detection for static thermal freezes, and verify onboard TensorRT deployment.

\bibliographystyle{IEEEtran}
\bibliography{refs}

\end{document}